\documentclass[conference]{IEEEtran}
\usepackage{cite}
\usepackage{amsmath,amssymb,amsfonts}
\usepackage{graphicx}
\usepackage{textcomp}
\usepackage{xcolor}

\usepackage{bm}
\usepackage{algorithm}
\usepackage{algorithmicx}
\usepackage{algpseudocode}
\usepackage{stfloats}
\usepackage{cuted}
\usepackage{capt-of}
\usepackage{multirow}
\usepackage{hyperref}

\begin{document}
\pagestyle{plain}
\thispagestyle{plain}

\title{CLORB: Augmenting ORB with Self-Generated Global Context}
\author{\IEEEauthorblockN{Masaki Satoh}
\IEEEauthorblockA{
\textit{Morpho, Inc.}\\
Tokyo, Japan \\
m-satoh@morphoinc.com}
}

\bstctlcite{BSTcontrol}

\maketitle

\IEEEpeerreviewmaketitle

\suppressfloats[t]

\begin{figure}[t]
    \centering
    \includegraphics[width=0.75\linewidth]{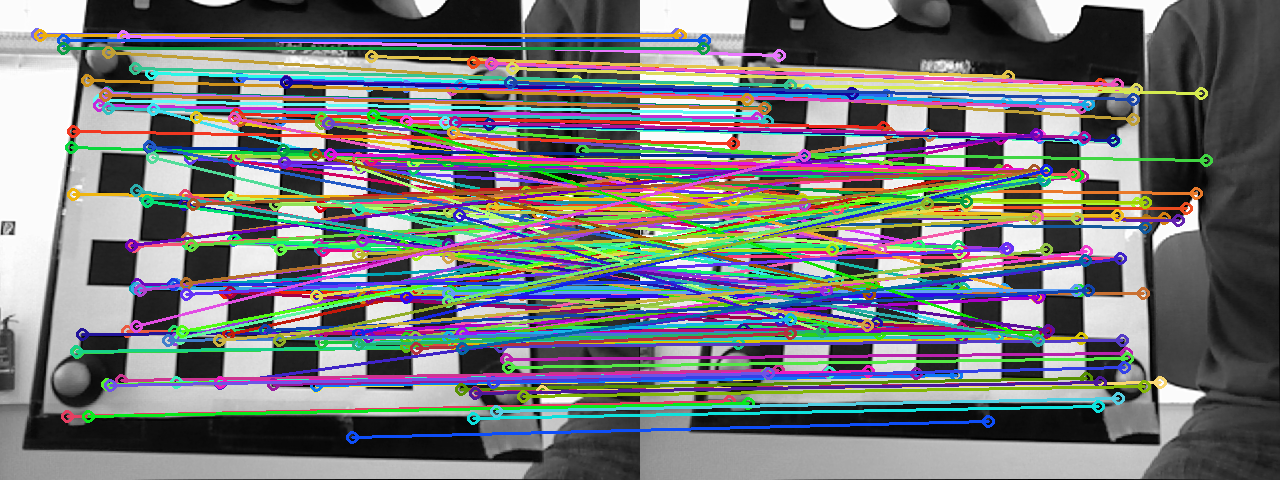}

    \vspace*{0.1cm}

    \includegraphics[width=0.75\linewidth]{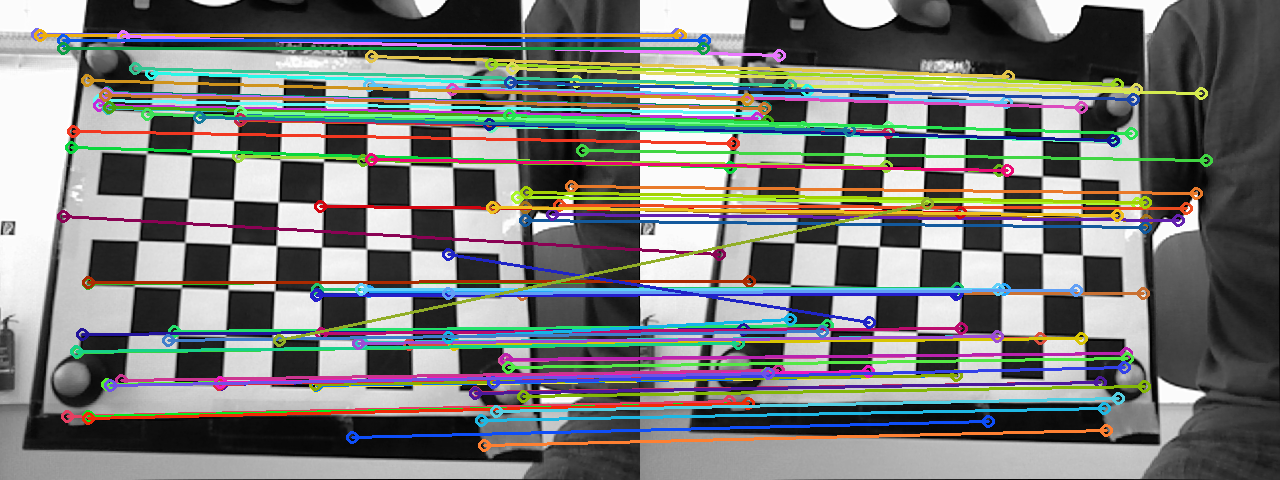}

    \vspace*{0.1cm}

    \includegraphics[width=0.75\linewidth]{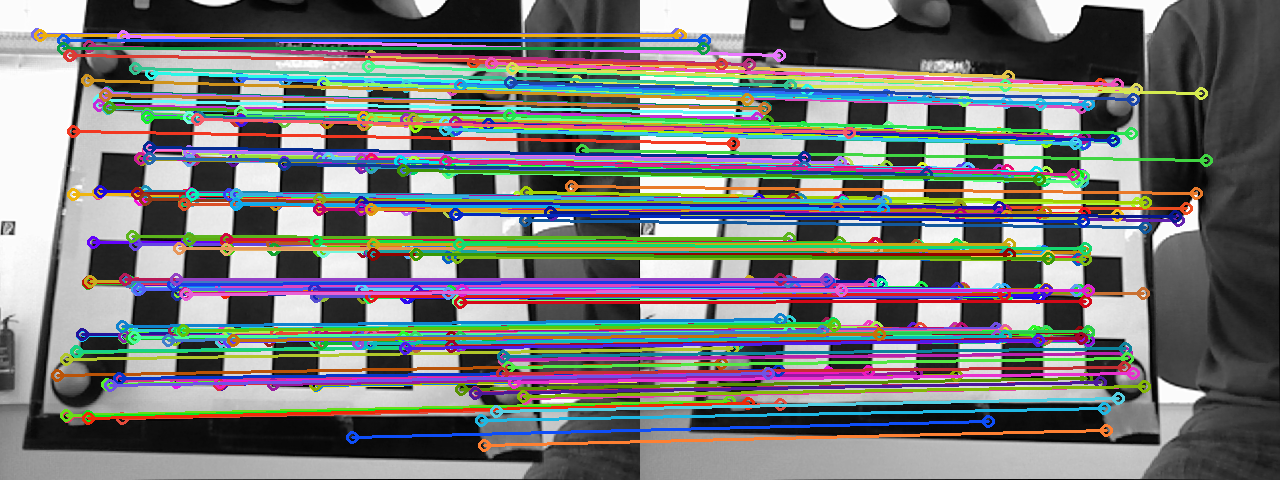}
    \caption{(Top) ORB's keypoint matching. (Middle) CLORB's keypoint matching after one iteration. (Bottom) CLORB's keypoint matching after five iterations. CLORB improves the matching performance by incorporating self-generated global context. With the first iteration, it reduces many mismatches, and subsequent iterations incrementally enhance the number of matched keypoints.}
    \label{fig:teaser}
\end{figure}

\begin{abstract}
We propose CLAD-augmented ORB (CLORB), a method that enhances keypoint matching by augmenting ORB (Oriented FAST and Rotated BRIEF) descriptors with self-generated global context. CLORB generates line correspondences from initial ORB matches by connecting matched keypoints with virtual lines. Using these line correspondences, CLORB computes CLAD (Contextual Line-Assisted Descriptor) binary descriptors and concatenates them with ORB descriptors to create augmented descriptors that capture both local and global information. By iteratively updating keypoint correspondences using the augmented descriptors, CLORB progressively improves matching performance. Our experiments on HPatches and TUM RGB-D datasets demonstrate that CLORB achieves better matching performance within a few iterations while maintaining computational efficiency suitable for real-time applications.
\end{abstract}

\section{Introduction}

Robust and efficient feature matching is crucial for many computer vision and robotic applications. One popular approach is ORB (Oriented FAST and Rotated BRIEF) \cite{rublee2011orb}, which offers a good balance between computational efficiency and matching accuracy. However, ORB primarily relies on local image patches, which can be ambiguous in challenging scenarios such as regions with repetitive textures or limited texture. One way to address this ambiguity is to incorporate global context, which provides additional cues for reliable matching. For example, when a set of reliably matched keypoints can be described by a homography, we can expect that other ambiguous keypoints in the same region should also conform to the same geometric transformation. This assumption reduces the search space for correct matches and improves the overall robustness of matching.

We can reframe this problem as augmenting standard descriptor vectors by incorporating global geometric constraints. Let $\bm{v} \in V$ be the original local descriptor vector and $\bm{g} \in G$ be a vector encoding the global geometric context. The augmented descriptor can then be represented as: $\bm{w} \equiv (\bm{v},\bm{g}) \in V \times G$. To perform matching using the augmented descriptors, we must define the distance between two vectors, $\bm{w}_1 = (\bm{v}_1,\bm{g}_1)$ and $\bm{w}_2 = (\bm{v}_2,\bm{g}_2)$. We use the following definition:
\begin{align}
    \mathrm{d}(\bm{w}_1,\bm{w}_2) \equiv
    \alpha \mathrm{d}_\mathrm{L}(\bm{v}_1,\bm{v}_2) + \beta \mathrm{d}_\mathrm{G}(\bm{g}_1,\bm{g}_2),
\end{align}
where $\mathrm{d}_\mathrm{L}(\bm{v}_1,\bm{v}_2)$ is the distance between local descriptor vectors and $\mathrm{d}_\mathrm{G}(\bm{g}_1,\bm{g}_2)$ is the distance between global context vectors. The weights $\alpha$ and $\beta$ control the relative importance of the local and global components. For ORB descriptors, $\mathrm{d}_\mathrm{L}(\bm{v}_1,\bm{v}_2)$ is the Hamming distance between binary vectors. In the case of homography-based global context, the global descriptor $\bm{g}$ comprises the spatial coordinates of the keypoint, and $\mathrm{d}_\mathrm{G}(\bm{g}_1,\bm{g}_2)$ can be defined using the transfer error of the keypoints under the estimated homography. However, this formulation poses a problem for the homography-based approach: it cannot be directly incorporated into the standard matching pipeline, which assigns a single descriptor vector to each keypoint and compares them using standard distance metrics such as Hamming distance, $L^1$ distance, or $L^2$ distance.

Recently, a new method called CLAD (Contextual Line-Assisted Descriptor) \cite{satoh2026clad} has been proposed to provide complementary matching information using global line correspondences. CLAD computes a binary descriptor for each keypoint, where each bit is determined based on how close the keypoint is to each matched line. The distance between CLAD descriptors is computed as the Hamming distance between binary vectors, just like standard ORB descriptors. Therefore, we can easily concatenate the CLAD descriptor with the ORB descriptor to form a single augmented descriptor with $\alpha=\beta=1$.

The remaining challenge is how to detect and match lines. The original CLAD paper \cite{satoh2026clad} uses HOME (Hough-space One-dimensional Matching of Extrema) \cite{satoh2026home}. Another option is to use a traditional line segment detector such as LSD (Line Segment Detector) \cite{von2010lsd} and match the detected segments using descriptors like LBD (Line Band Descriptor) \cite{zhang2013lbd}. However, HOME is designed for video frame processing, and LBD is computationally expensive for real-time applications. Moreover, with either choice, we need to perform additional matching steps to compute line correspondences, making real-time implementation challenging.

The simplest approach is to connect two keypoints matched by ORB with virtual lines and use these lines to define the global context for CLAD. This leverages the already available keypoint matches to generate line correspondences without requiring a separate line detection and matching pipeline. We call this approach CLORB (CLAD-augmented ORB). In this paper, we investigate how CLORB improves keypoint matching performance compared to standard ORB. Our primary focus is to show that self-generated global context, which is compatible with the standard matching pipeline, can enhance matching performance, rather than to claim that CLORB is superior to other methods.

Several methods have incorporated geometric context into local-feature matching. ContextDesc \cite{ContextDesc_2019_CVPR} augments local descriptors with contextual information from their surroundings, while DEGREE \cite{DEGREE} constructs geometric coordinate representations from seed correspondences. Virtual lines connecting keypoints have also been used for feature matching \cite{Liu_2012_BMVC,Ramalingam_2015_CVPR}. Our approach differs by encoding keypoint proximity to self-generated corresponding lines as a binary descriptor, allowing geometric context to be seamlessly incorporated into standard Hamming-distance-based matching without requiring a learned model.

\section{Method}

In this section, we first explain how to extract line correspondences and construct the CLAD descriptor from matched keypoints. Then, we discuss the robustness of our method against errors in initial ORB matches. Finally, we describe the construction of the CLORB descriptor.

\subsection{Constructing CLAD Descriptor from Matched Keypoints}

Assume that ORB detects $N$ keypoints in both images and $n$ of them are matched. By connecting each pair of matched keypoints with a virtual line, we can generate $n(n-1)/2$ lines. To construct CLAD descriptors, we need to compute the proximity of each keypoint to all these lines, requiring $Nn(n-1)/2$ proximity computations. This cost can become significant for large $N$. To reduce the computational burden, we randomly select $n_\mathrm{C}$ lines from the set of all $n(n-1)/2$ lines. When the number of matched keypoints is small or when $n(n-1)/2 < n_\mathrm{C}$, the remaining elements are padded with zero. In our implementation, the selection pattern is randomized independently for each iteration and each image pair.

CLAD then generates an $n_\mathrm{C}$-dimensional binary descriptor for each keypoint, where each dimension encodes whether the keypoint is close to one of the $n_\mathrm{C}$ selected lines: 1 if close and 0 otherwise. The proximity is defined as a condition where the perpendicular distance from the keypoint to the line is below a threshold $\sigma$.

\subsection{Robustness Against Initial Mismatches}

\label{subsec:initial}

Typical ORB matching usually contains some mismatches. We show that CLAD can still provide useful global context for improving matching performance even when these mismatches are present. If the accuracy ratio of the initial matches is $r$, then the accuracy of the self-generated line correspondences is approximately $r^2$. Let $\bm{v}$ be the CLAD descriptor of a keypoint in image 1 and $\bm{w}$ be that of a keypoint in image 2. The dimension of these descriptors is $n_\mathrm{C}$, with $r^2 n_\mathrm{C}$ elements corresponding to correct line matches. When $\bm{v}$ and $\bm{w}$ do not correspond to the same 3D point, whether line matches are correct or incorrect has little effect on the expected Hamming distance. Therefore, the Hamming distance is expected to follow a binomial distribution with success probability $p$, with expected value $p n_\mathrm{C}$ and standard deviation $\sqrt{p (1-p) n_\mathrm{C}}$. When $\bm{v}$ and $\bm{w}$ correspond to the same 3D point, the expected Hamming distance values for correct and incorrect line matches differ. For the correct match part, the success probability is much smaller than $p$ because the corresponding subsets of $\bm{v}$ and $\bm{w}$ are expected to be similar. For simplicity, we assume the distance for correct matches is zero. For the incorrect part, we use the same success probability $p$ because incorrect line matches behave similarly to non-corresponding keypoints. Thus, for a matched keypoint pair, the expected distance is $p (1 - r^2) n_\mathrm{C}$ with standard deviation $\sqrt{p (1-p) (1 - r^2) n_\mathrm{C}}$. If
\begin{align}
    \epsilon \equiv
    \frac{p n_\mathrm{C} - \sqrt{p (1-p) n_\mathrm{C}}}{p (1 - r^2) n_\mathrm{C} + \sqrt{p (1-p) (1 - r^2) n_\mathrm{C}}} > 1,
\end{align}
the two distance distributions are expected to be well separated, suggesting that CLAD can provide useful information for keypoint matching.

We estimate the value of $\epsilon$ by assuming $\sigma=4$, $n_\mathrm{C}=2000$, and VGA ($640\times480$) images. We first estimate the probability $p$ by considering randomly selected point pairs on the two images. The Hamming distance between a certain element of their CLAD descriptors is 1 if and only if one point lies in the proximity region of the corresponding line. Therefore,
\begin{align}
    p = 2 q ( 1 - q ),\quad q \simeq \frac{2\sigma}{\sqrt{w^2 + h^2}} \approx 0.01,
\end{align}
where $w$ and $h$ are the width and height of the image, respectively. When 30\% of ORB matches are incorrect (i.e., $r=0.7$), we have $\epsilon \simeq 1.35>1$. Although this is a rough estimate, our method is expected to work well even when ORB matches contain many errors.

\subsection{CLORB Descriptor}

When concatenating the CLAD descriptor with the ORB descriptor, the weight of the ORB and CLAD components in the final augmented descriptor is implicitly determined by their respective dimensions. The standard ORB descriptor has 256 dimensions, and typical values of $n_\mathrm{C}$ are much greater than 256. Thus, a naive concatenation would be dominated by the CLAD component. To balance the contributions of the ORB and CLAD components, we compress the CLAD descriptors to a fixed dimensionality.

Since line correspondences are generated dynamically from matched keypoints and differ across image pairs, computing complex dimensionality reduction on the fly for each pair would be computationally expensive. Instead, we use a simple approach. Because an arbitrary point is typically not in the proximity region of an arbitrary line, the original CLAD descriptor is sparse with most elements equal to 0. We can therefore compress the descriptor by grouping lines and taking the logical OR of their proximity values, which reduces dimensionality while preserving essential information. Let $n_\mathrm{D}$ be the dimensionality of the compressed descriptor. We randomly partition the $n_\mathrm{C}$ selected lines into $n_\mathrm{D}$ groups, each containing $\lceil n_\mathrm{C}/n_\mathrm{D} \rceil$ or $\lfloor n_\mathrm{C}/n_\mathrm{D} \rfloor$ lines. For each group, we compute a single binary value. When we use ordered random selection in line sampling, simple sequential grouping is sufficient. This produces an $n_\mathrm{D}$-dimensional compressed CLAD descriptor that balances the contributions of the ORB and CLAD components in the final augmented descriptor.

Finally, we concatenate the compressed CLAD descriptor with the original ORB descriptor to form the final augmented descriptor used for matching. Using these augmented descriptors, CLORB generates new keypoint correspondences, allowing us to iteratively perform the loop of CLORB descriptor construction and keypoint matching. We denote the number of iterations by $n_\mathrm{I}$. CLORB introduces four additional parameters: $n_\mathrm{C}$ (the number of selected lines), $n_\mathrm{D}$ (the dimensionality of the compressed CLAD descriptor), $n_\mathrm{I}$ (the number of iterations), and $\sigma$ (the proximity threshold), in addition to the standard ORB parameters.

\section{Experiments}

In this section, we test the performance of CLORB in comparison with standard ORB. For generic 3D scenes, it is difficult to obtain ground-truth correspondences for keypoints, making quantitative evaluation challenging. Therefore, we first test CLORB with image sequences from the HPatches benchmark \cite{hpatches_2017_cvpr}, which contains planar scenes with ground-truth homographies. For planar objects, homographies provide ground-truth correspondences for accurately evaluating keypoint matching performance. We use only sequences with viewpoint changes.

It is important to demonstrate that CLORB can also improve matching performance in more general 3D scenes where such ground-truth information is unavailable. For this purpose, we use the TUM RGB-D SLAM dataset \cite{sturm12iros}, which provides ground-truth camera poses that allow us to compute the fundamental matrix between pairs of frames. The fundamental matrix does not provide exact keypoint correspondences, but enables us to verify whether matches satisfy the epipolar constraint. We use ``freiburg1\_360'', ``freiburg1\_floor'', ``freiburg1\_desk'', and ``freiburg1\_room'' sequences from the ``Handheld SLAM'' category and call them the indoor sequences. To demonstrate how CLORB handles examples with many ORB mismatches, we use ``freiburg1\_rgb\_calibration'', ``freiburg2\_rgb\_calibration'', and ``freiburg3\_calibration\_rgb\_depth'' sequences from the ``Calibration Files'' category, which we call the checkerboard sequences. ORB is expected to produce many mismatches in the checkerboard sequences because the corners of checkerboards are locally similar to one another.

We use OpenCV's implementation of ORB with default parameters for keypoint detection and descriptor computation. However, the default ORB detects only 500 keypoints, which are selected based on Harris responses and typically concentrate on regions with strong corners, potentially missing uniform coverage. For this experiment, we set ORB to detect 4000 keypoints and then apply adaptive non-maximal suppression to select 1000 spatially well-distributed keypoints. We use Lowe's ratio test \cite{lowe2004sift} with a threshold of 0.75 for descriptor matching. For the CLORB parameters, we set $n_\mathrm{C} = 2000$, $n_\mathrm{D} = 256$, $n_\mathrm{I} = 5$, and $\sigma = 4$ pixels.

\subsection{Evaluation on HPatches}

\label{subsec:hpatches}

Because image resolutions in the HPatches benchmark vary, we first resize all images so that the long side is 640 pixels. Each benchmark category contains 6 images numbered 1 to 6, where the first image is the reference and the remaining 5 have varying viewpoint changes. We evaluate matching performance using transfer error, which measures the accuracy of keypoint correspondences by transferring keypoints from the target image to the reference image using the ground-truth homography and computing the distance between the transferred and detected keypoints.

\begin{figure*}[!htb]
    \centering
    \includegraphics[width=0.32\linewidth]{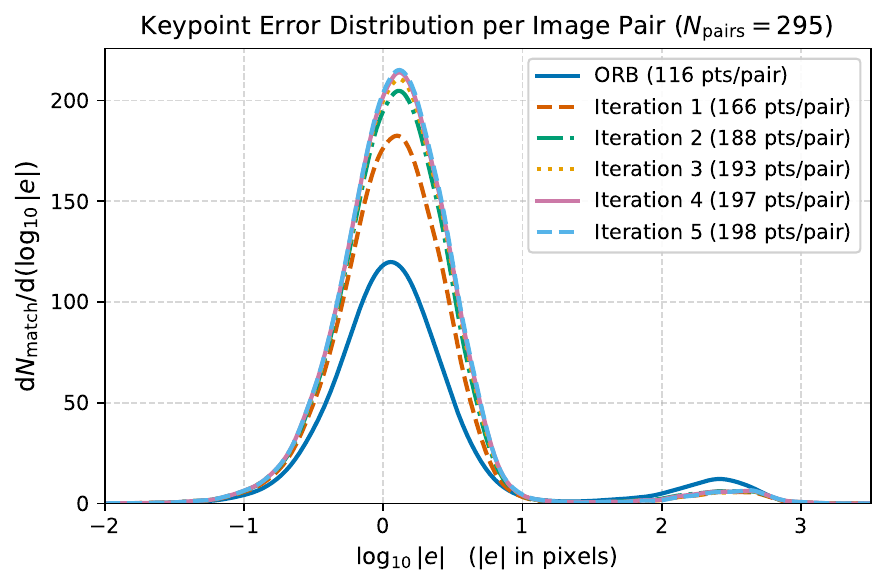}
    \includegraphics[width=0.32\linewidth]{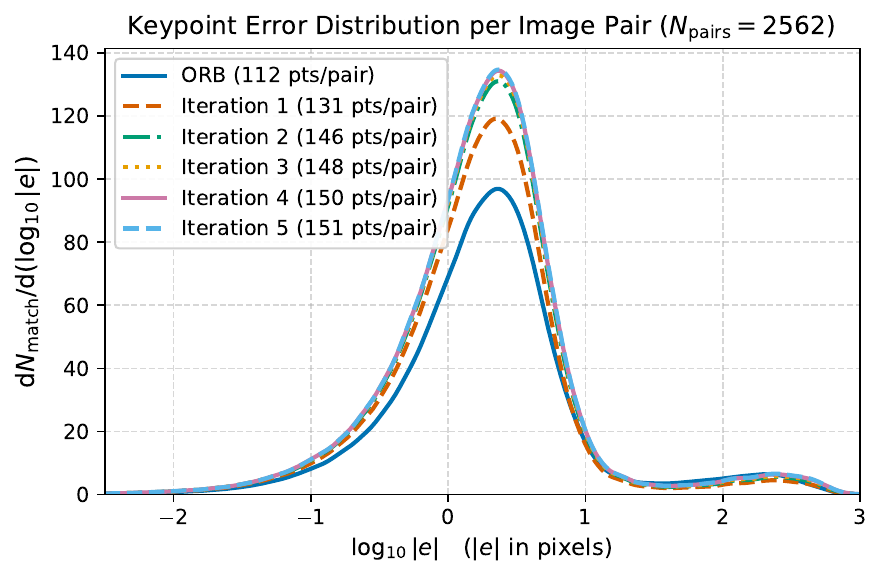}
    \includegraphics[width=0.32\linewidth]{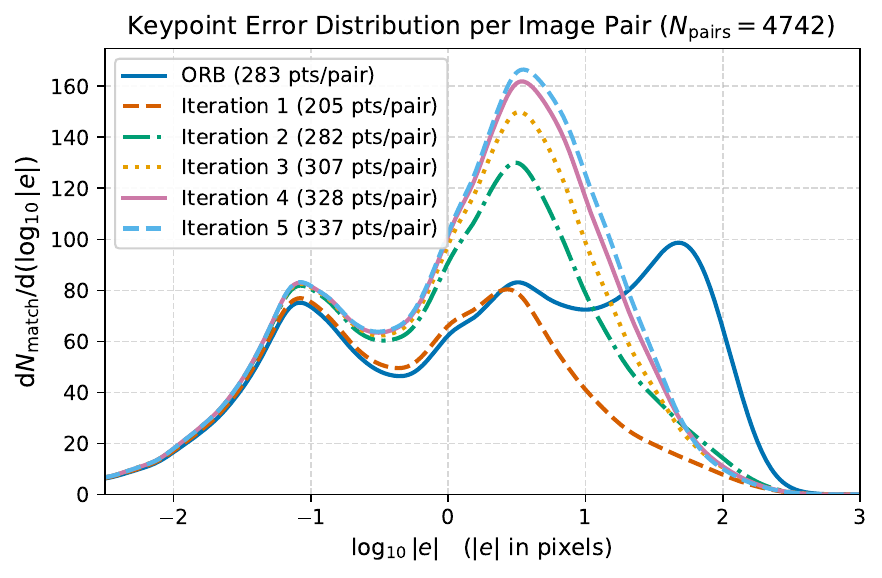}
    \caption{Distributions of keypoint matching errors for different iterations. (Left) HPatches benchmark. (Middle) Indoor sequences. (Right) Checkerboard sequences.}
    \label{fig:dist}
\end{figure*}

We plot the distribution of the logarithm of absolute transfer errors for different iterations of CLORB in the left panel of \figurename~\ref{fig:dist}. CLORB successfully reduces the number of outlier matches around $10^{2.5}$ and enhances the number of inlier matches while maintaining the overall distribution shape. Each iteration improves matching performance, with the most significant improvements occurring in the first two iterations.

\begin{figure}[!htb]
    \centering
    \includegraphics[width=0.64\linewidth]{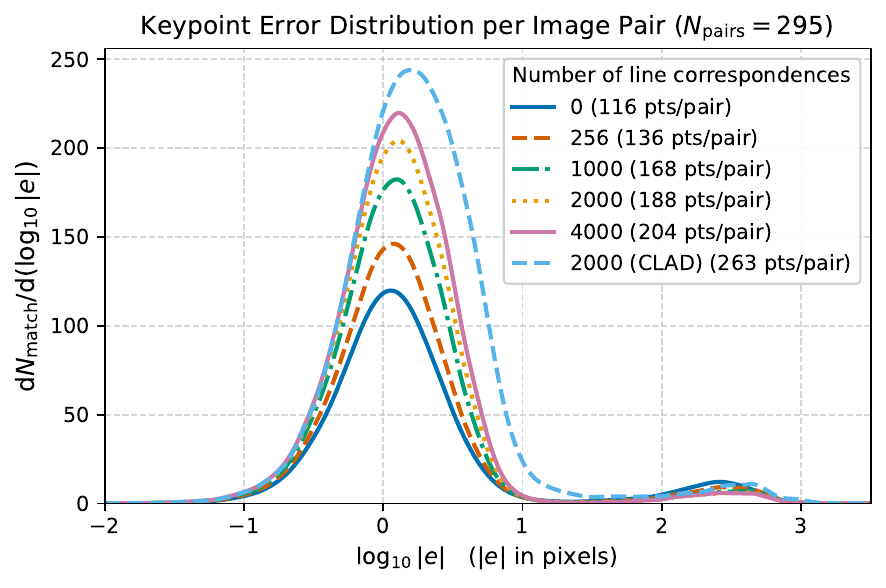}
    \caption{Distributions of keypoint transfer errors for different numbers of line correspondences $n_\mathrm{C}$ on the HPatches benchmark.}
    \label{fig:dist_n}
\end{figure}

To understand the impact of global context from line correspondences, we plot similar distributions for different numbers of line correspondences $n_\mathrm{C}$ in \figurename~\ref{fig:dist_n}. For this experiment, we set $n_\mathrm{I} = 2$. Note that the original ORB corresponds to 0 line correspondences in the graph. The curve labeled ``2000 (CLAD)'' represents the case where we generate 2000 line correspondences and use only CLAD descriptors for iterative matching, without concatenating with ORB descriptors. As expected, increasing the number of line correspondences improves matching performance while maintaining the distribution shape. The CLAD-only curve exhibits interesting behavior: it increases the number of matches but also increases errors in the distribution. This demonstrates that global context alone is insufficient for accurate localization and highlights the importance of combining it with local descriptors such as ORB.

\subsection{Evaluation on TUM RGB-D SLAM}

We use image pairs separated by 16 frames from the indoor and checkerboard sequences for evaluation. We do not use consecutive image pairs because the camera motion between consecutive frames is too small to be informative. Since the fundamental matrix cannot be reliably computed from two camera poses that are very close, we use the following formula when the distance between the optical centers is smaller than $10^{-4}$ m (the least significant digit in the TUM RGB-D dataset):
\begin{align}
    F = K^{-\mathrm{T}} [\bm{t}_{0}]_\times R K^{-1},\quad
    \bm{t}_{0} = ( 0, 0, 1 )^\mathrm{T},
\end{align}
where $K$ is the camera intrinsic matrix and $R$ is the relative rotation between the two camera poses \cite{hartley2003multiple}. Although this cannot be regarded as a true fundamental matrix, correct matches should satisfy the epipolar constraint with this $F$ when the optical centers coincide.

We show the distributions of keypoint matching errors in the middle and right panels of \figurename~\ref{fig:dist}. Here, we use the perpendicular distance between the keypoint and its corresponding epipolar line as the error metric. For the indoor sequences, each iteration improves matching performance by increasing the number of matches while maintaining the distribution shape. The first two iterations provide the most significant improvements, while further iterations yield diminishing returns. These behaviors are similar to those observed in the planar cases from the HPatches benchmark; however, improvement is more gradual due to the more complex 3D structure of the scenes. For the checkerboard sequences, the first iteration of CLORB suppresses large errors in the distribution, and subsequent iterations enhance the number of matches. We show an example of matching results from the checkerboard sequences in \figurename~\ref{fig:teaser}. These results demonstrate that CLORB effectively improves matching results even when the original ORB matches contain large errors, as discussed in Section~\ref{subsec:initial}.

Validity of CLORB relies on the assumption that the collinearity of keypoints is preserved across views. While this is mathematically guaranteed for planar objects, it may not strictly hold for general 3D scenes. The effectiveness of CLORB on the TUM dataset suggests that collinearity is sufficiently preserved in practice, possibly because geometric transformations between nearby video frames can often be approximated by homographies. Therefore, investigating the applicability and limitations of CLORB in more general 3D scenarios is an interesting direction for future work.

\subsection{Processing Time}

Finally, we measure the processing time of different components of our method on a laptop with an AMD Ryzen 7 7735U CPU and 32 GB RAM. We use the HPatches dataset resized such that the long side of each image is 640 pixels, as described in Section~\ref{subsec:hpatches}. The parameters are set to the same values used in the experiments above. The mean processing times for each operation are as follows: 26.7 ms for ORB keypoint detection, 2.1 ms for ORB descriptor computation, 1.6 ms for ORB matching, 5.5 ms per iteration for CLORB descriptor computation, and 1.7 ms per iteration for CLORB matching. ORB keypoint detection requires significant processing time because we configured ORB to detect 4000 keypoints followed by adaptive non-maximal suppression. These results are promising since we have not thoroughly optimized the implementation. Moreover, our experiments show that only a few iterations of CLORB are needed to achieve significant improvements in matching performance, which helps mitigate the overall computational cost.


\section{Conclusion}

In this paper, we have presented CLORB, a method for improving ORB matching performance by iteratively generating global line correspondences and refining keypoint matches accordingly. Our experiments on various datasets demonstrate that CLORB improves matching performance compared with standard ORB, highlighting its potential for applications requiring robust feature matching.

There are many opportunities for future work, such as optimizing the CLORB implementation for real-time applications, refining the algorithms for generating line correspondences and dimensionality reduction of CLAD descriptors, and exploring the integration of CLAD with other feature matching frameworks.

\section*{Acknowledgment}

The author thanks Takeshi Miura for fruitful discussions and Masaki Hilaga for his support and for allowing this research as part of the author's corporate work. The author used OpenAI’s ChatGPT, Google Gemini, and GitHub Copilot to assist with language editing, manuscript organization, presentation improvement, and the development of experimental and visualization code. The author takes full responsibility for the research and the final manuscript.

\bibliographystyle{IEEEtran}
\bibliography{references}

\end{document}